\def\isarxiv{1}
\ifdefined\isarxiv
\documentclass[sigconf,nonacm]{acmart}
\else
\documentclass[sigconf,anonymous,review]{acmart}
\acmConference[KDD '27]{Proceedings of the 33rd ACM SIGKDD Conference on Knowledge Discovery and Data Mining}{August 2027}{Toronto, ON, Canada}
\acmYear{2027}
\fi

\usepackage{amsmath}
\usepackage{booktabs}
\usepackage{multirow}
\usepackage{graphicx}
\usepackage{algorithm}
\usepackage{algorithmic}
\usepackage{enumitem}
\usepackage{stfloats}
\usepackage{multicol}

\renewcommand\footnotetextcopyrightpermission[1]{}

\begin{document}

\title{Discovering Efficient Formulas from Code World Models}

\ifdefined\isarxiv
\author{Kai Ruan}
\affiliation{%
  \institution{Gaoling School of Artificial Intelligence\\Renmin University of China}
  \city{Beijing}
  \country{China}
}

\author{Hao Sun}
\authornote{Corresponding author.}
\affiliation{%
  \institution{Gaoling School of Artificial Intelligence\\Renmin University of China}
  \city{Beijing}
  \country{China}
}
\email{haosun@ruc.edu.cn}
\else
\author{Anonymous Author(s)}
\affiliation{%
  \institution{Anonymous Institution}
  \city{Anonymous City}
  \country{Anonymous Country}
}
\fi

\begin{abstract}
Interactive three-dimensional worlds, physical simulations, and procedural scenes are increasingly shipped as standalone HTML programs in Three.js, WebGL2, WebGPU, and JavaScript.
Without precomputed lookup textures, these code world models evaluate radiative transfer, optics, aerodynamics, plasma transport, and quantum mechanics at runtime.
Yet when closed-form expressions are absent or unstable in single precision, authors and coding agents fall back to iterative loops such as ray marches, linear panel solves, root finders, and long trajectory integrators.
These loops inflate arithmetic cost and introduce horizon banding, lensing distortion, and integration drift.
Here we show how an autonomous neuro-symbolic agent can distill compact, verified single-precision closed-form expressions directly from executable world code.
Our agent mines governing physics loops from public repositories, builds converged continuum solvers, screens candidate dimensionless coordinates through nearest-neighbor variance analysis, targets singular boundaries via committee disagreement, and certifies every expression with single-precision interval bounds.
Across 3,811 purified standalone worlds and 32 independent physical solvers with no prior closed-form solution, a fixed display-fidelity threshold separates two operating regimes.
On discretization-limited loops, certified formulas cut geometric-mean arithmetic cost by \textbf{157.4$\times$} while improving mean single-precision accuracy by \textbf{80.5\,dB}; on over-iterated solvers, they compress compute sharply above display tolerance with guaranteed numerical safety and strong extrapolation.
Patched into ten unmodified standalone worlds, these formulas remove visual defects and accelerate both JavaScript physics engines and hardware-timed WebGL2 passes.\ifdefined\isarxiv\par\smallskip\noindent\textbf{Code:} \href{https://github.com/x66ccff/code-world-formulas}{\textcolor[HTML]{0052CC}{\texttt{https://github.com/x66ccff/code-world-formulas}}}\fi
\end{abstract}




\maketitle

\section{Introduction}

Interactive three-dimensional worlds and procedural scenes are shifting from pixel diffusion toward executable program synthesis~\citep{tang2024worldcoder,chen2026cwm,gao20263dcodeverse,bakshi2026worldbench}.
Developers and coding agents package geometry, atmospheric optics, aerodynamics, plasma confinement, and quantum mechanics into single-entry HTML files written in JavaScript, OpenGL Shading Language (GLSL), and WebGPU Shading Language (WGSL).
Unlike neural video generators that predict frames pixel by pixel, code world models evaluate explicit mathematical laws at every rendered pixel and simulation step.

\begin{figure*}[t]
\centering
\includegraphics[width=\textwidth]{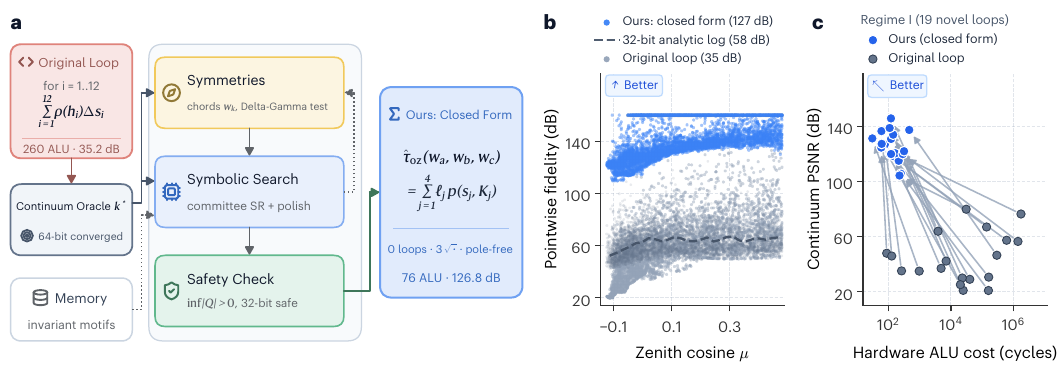}
\Description{Architecture diagram mapping an original runtime loop via a converged continuum oracle to a verified single-precision closed form alongside ozone horizon fidelity scatter and 19-kernel Regime I cost-fidelity shift scatter.}
\caption{Distilling certified closed-form surrogates from code world models: \textbf{a}, continuum-grounded distillation from a runtime loop to a certified closed form; \textbf{b}, ozone horizon fidelity across zenith cosine $\mu$; \textbf{c}, ALU cost versus 32-bit PSNR across 19 discretization-limited loops.}
\label{fig:overview}
\end{figure*}

Single-file distribution creates a sharp numerical bottleneck.
Commercial engines store non-elementary integrals inside precomputed multi-dimensional lookup textures~\citep{hillaire2020sky}, whereas standalone HTML worlds rarely bundle binary tables and stall on startup when baking high-dimensional grids.
When a coupled physical law lacks a compact single-precision closed form, authors insert loops into hot shaders and JavaScript ticks: radiative marches, panel solves, root iterations, and trajectory integrators.

These runtime loops fail in two distinct ways.
First, discretization-limited loops constrained by frame budgets or WebGL2 single precision solve distorted physics: coarse shells paint horizon bands, truncated root loops warp underwater caustics, and explicit steps drift on stiff trajectories.
Even textbook antiderivatives suffer severe single-precision cancellation near curved planetary limbs.
Second, over-iterated solvers burn thousands to millions of arithmetic logic unit (ALU) cycles on invisible sub-pixel precision.

Existing tools leave this gap open.
Floating-point rewriters preserve algebraic semantics or target univariate libraries~\citep{panchekha2015herbie,saiki2024chassis,regehr2026growlibm}.
Shader simplification mutates code visually without continuum oracles or formal pole bounds~\citep{sitthiamorn2011gp,wang2014shader,chen2026perceptune}.
Adaptive Antoulas--Anderson (AAA) fits~\citep{nakatsukasa2018aaa} are univariate and prone to spurious poles, while symbolic regression~\citep{udrescu2020aifeynman,cranmer2023pysr,ruan2026pse} and language-model search~\citep{romera2024funsearch,shojaee2025llmsr,novikov2025alphaevolve} stall on coupled inputs or blow up outside training boxes.

Can an autonomous agent mine governing physics loops from public code worlds and distill certified closed forms?
Figure~\ref{fig:overview} previews our framework and results.
Rather than imitating coarse loops or rediscovering textbook formulas, our agent builds a converged continuum solver, screens dimensionless and symmetry coordinates via nearest-neighbor variance analysis~\citep{stefansson1997gamma}, targets singular boundaries through committee disagreement, and certifies branchless closed forms with single-precision interval bounds.

Across 3,811 purified worlds and 32 independent solvers without prior closed forms, this yields a clean two-regime policy (Table~\ref{tab:main}).
On coarse loops, certified surrogates gain both speed and continuum fidelity; on over-iterated solvers, they compress compute cleanly while maintaining strong extrapolation.
Our contributions are:
\begin{itemize}[leftmargin=1.2em,itemsep=1.2pt]
  \item \textbf{Purified corpus and independent benchmark.} We curate 3,811 verified worlds from 4,974 standalone repositories via syntax-tree filtering validated on disjoint holdouts, excluding equations with prior closed-form solutions (Section~\ref{sec:corpus}; Figure~\ref{fig:corpus}; Table~\ref{tab:corpus}).
  \item \textbf{Continuum-grounded distillation.} Our agent unifies continuum oracles, coordinate screening, committee sampling, symbolic search, and single-precision safety (Section~\ref{sec:method}; Algorithm~\ref{alg:discovery}).
  \item \textbf{Multi-physics benchmark and live profiling.} We test 32 independent loops against classical laws, Chebyshev, tables, and rational fits across ten live worlds (Section~\ref{sec:experiments}; Figures~\ref{fig:pareto}--\ref{fig:dropin}; Tables~\ref{tab:main}--\ref{tab:ood}).
\end{itemize}

\section{Related Work}

\paragraph{Code World Models.}
WorldCoder~\citep{tang2024worldcoder} and Code World Model~\citep{chen2026cwm} represent dynamics as code.
Recent suites~\citep{gao20263dcodeverse,bakshi2026worldbench} test Three.js synthesis, while \citet{song2026wrongphysics} show generated simulation scripts can encode wrong governing equations.
We mine standalone HTML worlds and replace slow or biased loops with certified closed forms.

\paragraph{Shader Simplification and Approximation.}
Shader optimizers~\citep{sitthiamorn2011gp,wang2014shader,brady2014genbrdf,chen2026perceptune} mutate code without continuum oracles or formal pole bounds.
Numerical rewriters~\citep{panchekha2015herbie,saiki2024chassis,regehr2026growlibm,real2023autonumerics} optimize expressions or univariate routines, while AAA~\citep{nakatsukasa2018aaa} produces univariate rational fits prone to Froissart poles.
Hand-derived graphics and engineering laws~\citep{hunt1979direct,schlick1994fresnel,wyman2013cie} require manual effort.
Our agent automates multivariate distillation with exact envelopes and safety bounds.

\paragraph{Symbolic Search and Scientific Agents.}
Symbolic discovery spans three regimes.
First, evolutionary~\citep{cranmer2023pysr}, recursive~\citep{udrescu2020aifeynman}, parallel enumeration~\citep{ruan2026pse}, and concept-library methods~\citep{grayeli2024lasr} recover equations from tabular data.
Second, scientific agents~\ifdefined\isarxiv\citep{romera2024funsearch,shojaee2025llmsr,novikov2025alphaevolve,yang2026kepleragent,yu2026asys,ruan2026threebody}\else\citep{romera2024funsearch,shojaee2025llmsr,novikov2025alphaevolve,yang2026kepleragent,yu2026asys}\fi{} query simulators to refine hypotheses.
Third, we bring symbolic discovery to wild executable software where physics is non-elementary, obscured by coarse loops, and bound by single-precision latency and safety limits.

\section{World Corpus and Problem Setup}
\label{sec:corpus}

\paragraph{AST Corpus Purification and Disjoint Holdouts.}
We collected 4,974 standalone HTML worlds created before December 2026 across Three.js, WebGL, WebGPU, and Canvas repositories, deduplicated across an initial crawl and five expansion passes.
A frozen four-stage AST classifier purges twelve non-physics failure modes with zero threshold changes (Table~\ref{tab:corpus}).

\begin{table}[t]
\centering
\caption{Frozen AST corpus purification and holdout checks.}
\label{tab:corpus}
\small
\setlength{\tabcolsep}{3.1pt}
\begin{tabular}{llrrrr}
\toprule
\textbf{Eval Set} & \textbf{Filter Stage} & \textbf{Prec.} & \textbf{Rec.} & \textbf{$F_{1}$} & \textbf{AUC} \\
\midrule
\multirow{3}{*}{Dev (250)}
 & Initial Crawl & 78.8\% & 100.0\% & 0.881 & 0.725 \\
 & Recall Filter & 83.8\% & 97.5\% & 0.901 & 0.861 \\
 & AST Final & \textbf{97.9\%} & 93.9\% & \textbf{0.959} & \textbf{0.961} \\
\midrule
\multirow{3}{*}{Holdout (100)}
 & Initial Crawl & 82.0\% & 100.0\% & 0.901 & 0.786 \\
 & Recall Filter & 86.2\% & 98.8\% & 0.921 & 0.850 \\
 & AST Final & \textbf{97.4\%} & 91.5\% & \textbf{0.943} & \textbf{0.953} \\
\midrule
\multirow{3}{*}{OOC (100)}
 & Initial Crawl & 57.0\% & 100.0\% & 0.726 & 0.843 \\
 & AST (Auto) & 88.3\% & 93.0\% & 0.906 & 0.951 \\
 & AST (Adj.) & \textbf{91.7\%} & \textbf{100.0\%} & \textbf{0.957} & \textbf{0.989} \\
\midrule
\textbf{Final Pool} & \textbf{Category} & \textbf{Count} & \textbf{Perm.} & \textbf{GLSL} & \textbf{WGSL} \\
\midrule
\multirow{3}{*}{Purified}
 & Clean Worlds & 3,811 & 1,295 & \textendash & \textendash \\
 & All Loops & 68,478 & \textendash & 2,033 & 109 \\
 & Physics Solvers & \textbf{22,516} & \textendash & \textbf{1,456} & \textbf{97} \\
\bottomrule
\end{tabular}
\end{table}

\begin{figure}[b!]
\centering
\includegraphics[width=\columnwidth]{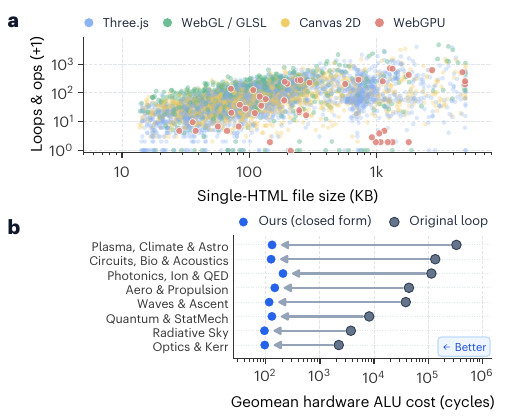}
\Description{Log-log scatter of 3,811 purified single-entry HTML repositories by backend, paired with horizontal geometric-mean ALU reduction plot across eight multi-physics domains.}
\caption{Purified HTML world corpus and domain ALU cuts.}
\label{fig:corpus}
\end{figure}

The frozen AST classifier generalizes across development, in-cohort holdout, and an out-of-cohort holdout from later recall streams with zero threshold drift (Table~\ref{tab:corpus}), yielding verified worlds with over one-third under permissive open-source licenses alongside governing physics solvers (Figure~\ref{fig:corpus}a).

\paragraph{Prior-Art Screening.}
From 22,516 physics loops, we select self-contained scalar observables with converged oracles, distinct physical families, and no prior closed-form solutions in the published literature (excluding Airy, Chapman, Kepler, Schwarzschild, and Fresnel, while retaining roots such as Ferrari's quartic that break down under single-precision cancellation).
This yields thirty-two independent solver loops across thirty distinct repositories with zero shared-loop pairs and three-quarters under permissive open-source licenses (Appendix~\ref{app:tasks}).

\paragraph{Continuum-Grounded Surrogate Objective.}
Let $k_{\mathrm{loop}} : \mathcal{D} \to \mathbb{R}$ be a finite-step loop over $\mathcal{D} \subset \mathbb{R}^{d}$ with continuum limit $k^{\star}$.
We write surrogates as $f(x) = \Psi\bigl(x, g(\Phi(x))\bigr)$, where $\Phi : \mathcal{D} \to \mathcal{Z} \subset \mathbb{R}^{p}$ ($p < d$) maps inputs to dimensionless similarity or symmetry coordinates, $g \in \mathcal{G}$ is elementary, and $\Psi$ restores scaling and exact asymptotics.
After common subexpression elimination on active invariants $\Phi_{\mathrm{used}}$, hardware cost is
\begin{equation}
  C_{\mathrm{ALU}}(f) = C_{\mathrm{ALU}}(\Phi_{\mathrm{used}}) + C_{\mathrm{ALU}}(g) + C_{\mathrm{ALU}}(\Psi),
  \label{eq:alu_cost}
\end{equation}
using GPU weights of one cycle for add or multiply, four for division or square root, eight for transcendentals, and twelve for powers.

With continuum span $\Delta y = \sup_{\mathcal{D}} k^{\star} - \inf_{\mathcal{D}} k^{\star}$ and single-precision evaluation $\tilde{f}_{\mathrm{fp32}}$, held-out fidelity over $\mathcal{P}_{\mathcal{D}}$ is
\begin{equation}
  \mathrm{PSNR}_{\mathrm{fp32}}(f, k^{\star}) = 20 \log_{10} \frac{\Delta y}{\sqrt{\mathbb{E}_{x \sim \mathcal{P}_{\mathcal{D}}} \bigl\|\tilde{f}_{\mathrm{fp32}}(x) - k^{\star}(x)\bigr\|^{2}}}.
  \label{eq:psnr}
\end{equation}
Because rounding RMS lies below one unit in the last place and bulk values sit below span $\Delta y$, span-normalized 32-bit PSNR can exceed the nominal single-precision ceiling; verbatim loops use a uniform single-precision baseline alongside native double-precision checks.
Over bounding box $\mathcal{D}_{\mathrm{box}} \supseteq \Phi(\mathcal{D})$ with divisors $\mathcal{Q}(g)$ and pole margin $\varepsilon_{\mathrm{safe}} > 0$, our objective solves
\begin{equation}
  \begin{aligned}
    \max_{f = \Psi(\cdot, g \circ \Phi)} \quad & \mathrm{PSNR}_{\mathrm{fp32}}(f, k^{\star}) - \lambda \, C_{\mathrm{ALU}}(f) \\
    \text{s.t.} \quad & \inf_{z \in \mathcal{D}_{\mathrm{box}}} |q(z)| \ge \varepsilon_{\mathrm{safe}} \quad \forall q \in \mathcal{Q}(g),
  \end{aligned}
  \label{eq:objective}
\end{equation}
where $\lambda > 0$ traces the speed-accuracy frontier.
Proposition~\ref{prop:regimes} formalizes when replacement delivers both speed and fidelity versus budgeted compression.

\begin{proposition}[Loop Error and Operating Regimes]
\label{prop:regimes}
For an order-$q$, $N_{\mathrm{step}}$-step loop with condition factor $\kappa_{\mathrm{loop}}$ and single-precision roundoff $\varepsilon_{\mathrm{fp32}}$, continuum errors obey
\begin{equation}
  e_{\mathrm{loop}} \le c_{1} N_{\mathrm{step}}^{-q} + \kappa_{\mathrm{loop}}\,\varepsilon_{\mathrm{fp32}}, \qquad
  e_{f} \le \|f - k^{\star}\|_{2} + \kappa_{f}\,\varepsilon_{\mathrm{fp32}}.
\end{equation}
Fixing a display tolerance $\tau_{\mathrm{disp}} = 80\,\mathrm{dB}$ a priori on $k_{\mathrm{loop}}$ alone separates \emph{Regime~I} (discretization-limited loops below $\tau_{\mathrm{disp}}$) from \emph{Regime~II} (converged loops at or above $\tau_{\mathrm{disp}}$).
\end{proposition}
Intuitively, this threshold separates loops that distort physics from loops that overspend compute on sub-pixel precision.

\section{Neuro-Symbolic Surrogate Distillation}
\label{sec:method}

\begin{figure*}[t]
\centering
\includegraphics[width=\textwidth]{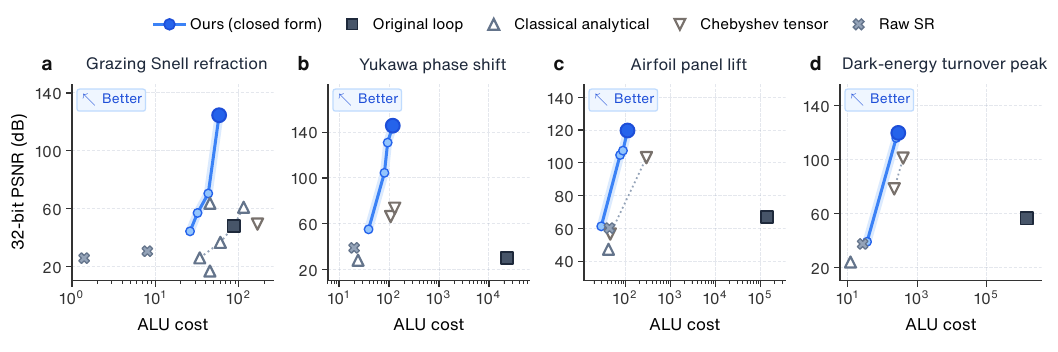}
\Description{Four Pareto frontier plots showing 32-bit PSNR in decibels against log ALU cost for grazing Snell refraction, Yukawa scattering shift, airfoil panel lift, and dark-energy turnover peak.}
\caption{Continuum PSNR versus ALU cost for Snell refraction, Yukawa scattering, airfoil lift, and dark-energy turnover.}
\label{fig:pareto}
\end{figure*}

\subsection{Continuum Oracles and Coordinate Screening}

From the loop AST, the agent identifies the ODE, implicit root, linear solve, or integral and builds a double-precision solver $k^{\star}$ verified by quadrature or Dormand--Prince refinement.
It proposes maps $\Phi(x)$ from Buckingham-$\Pi$ ratios, Lie scaling symmetries, or cancellation-free geometric chords.

To reject lossy maps early, we apply a nearest-neighbor variance screen (the Delta test, related to the Gamma test~\citep{stefansson1997gamma}).
Given samples $\{(x_i, y_i)\}_{i=1}^{N}$ with reduced-space nearest neighbor $\nu(i)$, empirical neighbor variance and screen score $S_{\mathrm{DG}}$ are
\begin{equation}
  \begin{aligned}
    \hat{\sigma}_{\mathrm{nn}}^{2}(\Phi) &= \frac{1}{2N} \sum_{i=1}^{N} \bigl(y_i - y_{\nu(i)}\bigr)^{2}, \\
    S_{\mathrm{DG}}(\Phi) &= 20 \log_{10}\!\bigl(\Delta y / \hat{\sigma}_{\mathrm{nn}}(\Phi)\bigr).
  \end{aligned}
  \label{eq:knn_sufficiency}
\end{equation}
Because neighbor spacing adds Lipschitz bias, $S_{\mathrm{DG}}$ acts as a dependency screen rejecting incomplete maps below $\tau_{\mathrm{DG}}$.

\begin{proposition}[Delta-Test Finite-Sample Separation]
\label{prop:dg}
Suppose $k^{\star}(x) = h(\Phi(x)) + \eta(x)$ on compact $\mathcal{Z} \subset \mathbb{R}^{p}$ with $L$-Lipschitz $h$ and unexplained conditional variance $v_{\mathrm{loss}}$.
For $N$ independent samples with bounded density on $\mathcal{Z}$,
\begin{equation}
  v_{\mathrm{loss}} \le \mathbb{E}\bigl[\hat{\sigma}_{\mathrm{nn}}^{2}(\Phi)\bigr] \le v_{\mathrm{loss}} + C_{p}\,L^{2}\,N^{-2/p}.
\end{equation}
Lossless maps ($v_{\mathrm{loss}} = 0$) vanish as $N$ grows, whereas lossy maps hit a positive floor regardless of sample size.
\end{proposition}
Intuitively, valid invariants collapse scatter quickly with data, while incomplete maps stall at a hard noise floor.

\begin{algorithm}[t]
\caption{Continuum-Grounded Closed-Form Distillation}
\label{alg:discovery}
\begin{algorithmic}[1]
\REQUIRE Mined world loop $k_{\mathrm{loop}}$, domain $\mathcal{D}$, memory archive $\mathcal{M}$
\ENSURE Verified single-precision surrogate $f^{\star}$
\STATE Synthesize converged continuum solver $k^{\star}$ from $k_{\mathrm{loop}}$
\STATE Retrieve symmetry motifs from symbolic memory $\mathcal{M}$
\REPEAT
  \STATE Propose atomic invariant map $\Phi$ and asymptotic envelope $\Psi$
  \STATE Compute Delta-test score $S_{\mathrm{DG}}(\Phi)$ via Eq.~\eqref{eq:knn_sufficiency}
\UNTIL{$S_{\mathrm{DG}}(\Phi) \ge \tau_{\mathrm{DG}}$}
\STATE Sample initial dataset $\mathcal{S}$ from $k^{\star}$ over $\mathcal{D}$
\FOR{round $t = 1$ to $T$}
  \STATE Run symbolic regression on $\Phi(\mathcal{S})$
  \STATE Polish constants via trust-region least squares against $k^{\star}$
  \STATE Certify candidates via single-precision interval bounds Eq.~\eqref{eq:interval_cert}
  \STATE Query $k^{\star}$ on committee points maximizing Eq.~\eqref{eq:active_acquisition}
\ENDFOR
\STATE Return Pareto-optimal $f^{\star}$ under Eq.~\eqref{eq:objective} and update $\mathcal{M}$
\end{algorithmic}
\end{algorithm}

\subsection{Zero-Oracle Active Committee Search}

Approximation errors cluster along narrow singular manifolds: planetary horizons, grazing refraction knees, resonance peaks, and diode-clipper thresholds.
Uniform grids waste expensive oracle calls in smooth interiors while under-sampling boundaries.
Given committee $\{f_1, \dots, f_K\}$ and unlabeled pool $\mathcal{U} \subset \mathcal{D}$, acquisition evaluates only cheap closed forms:
\begin{equation}
  a(x) = \max_{1 \le u < v \le K} \bigl|f_{u}(\Phi(x)) - f_{v}(\Phi(x))\bigr| \cdot \min_{s \in \mathcal{S}} \|\Phi(x) - \Phi(s)\|_{2}.
  \label{eq:active_acquisition}
\end{equation}
Only the selected batch queries $k^{\star}$ and joins $\mathcal{S}$, followed by bounded symbolic regression and trust-region least-squares polishing.

\subsection{Interval Certification and Memory}

Rational fits often hide poles between samples, while analytical forms can overflow or cancel in single precision.
We partition $\mathcal{D}_{\mathrm{box}}$ into subboxes $\{\mathcal{I}_{b}\}_{b=1}^{B}$ and evaluate candidates via outward-rounded single-precision (IEEE-754 32-bit) interval arithmetic, bracketing constants to 24-bit significand bounds and widening GPU transcendentals to OpenGL ES tolerances.
Across divisors $q$, radicands $r$, and logarithm arguments $\ell$, certification enforces
\begin{equation}
  \begin{aligned}
    \inf |q^{\sharp}_{\mathrm{fp32}}(\mathcal{I}_{b})| &\ge \varepsilon_{\mathrm{safe}},\quad
    \inf r^{\sharp}_{\mathrm{fp32}}(\mathcal{I}_{b}) \ge 0, \\
    \inf \ell^{\sharp}_{\mathrm{fp32}}(\mathcal{I}_{b}) &\ge \varepsilon_{\mathrm{safe}},\quad
    \sup |f^{\sharp}_{\mathrm{fp32}}(\mathcal{I}_{b})| < \mathrm{FLT\_MAX},
  \end{aligned}
  \label{eq:interval_cert}
\end{equation}
for all $\mathcal{I}_{b}$, embedding lightweight clamping guards where needed to certify pole-free, overflow-free WebGL2 \texttt{highp float} execution.

\begin{proposition}[Interval Soundness and Leading Asymptotics]
\label{prop:soundness}
If Eq.~\eqref{eq:interval_cert} holds under outward single-precision interval arithmetic with transcendental ULP widening across every subbox covering $\mathcal{D}_{\mathrm{box}}$, no single-precision input in $\mathcal{D}_{\mathrm{box}}$ causes division below $\varepsilon_{\mathrm{safe}}$, negative radicands, non-positive logarithms, or overflow.
If envelope $\Psi$ also factors an exact asymptotic profile with $g^{\star}(\Phi(x)) \to 1$ and $g(\Phi(x)) \to 1$ analytically at the asymptotic limit, $f$ preserves exact leading asymptotic scaling.
\end{proposition}
Intuitively, outward enclosures rule out hidden in-box poles, while exact envelopes anchor asymptotic limits (finite-offset out-of-box fidelity is tested empirically in Table~\ref{tab:ood}).

Certified invariant templates are stripped of constants and stored in symbolic memory $\mathcal{M}$ for zero-leakage cross-domain transfer.
Our Gemini 4 Neon agent, orchestrated inside the Antigravity harness, pairs coordinate refinement with symbolic regression and trust-region polishing, selecting models on a disjoint validation split before held-out and fresh-seed evaluation (Appendix~\ref{app:tasks}).

\section{Experiments}
\label{sec:experiments}

\begin{table*}[t]
\centering
\caption{Geometric-mean ALU cost, 32-bit continuum PSNR (dB), and numerical safety across 32 independent physics loops.}
\label{tab:main}
\small
\setlength{\tabcolsep}{3.6pt}
\begin{tabular}{llrrrrrrrrrr}
\toprule
 & & \multicolumn{3}{c}{\textbf{ALU Cost (Geo.)}} & \multicolumn{5}{c}{\textbf{Baseline FP32 PSNR (dB)}} & \multicolumn{2}{c}{\textbf{Ours (Certified)}} \\
\cmidrule{3-5}\cmidrule{6-10}\cmidrule{11-12}
\textbf{Group} & \textbf{Domain / Regime} & \textbf{Loop} & \textbf{Ours} & \textbf{Cut} & \textbf{Loop32} & \textbf{Class.} & \textbf{PySR+$\Phi_0$} & \textbf{Cheb-H} & \textbf{LUT} & \textbf{FP32 / Fresh} & \textbf{Safe} \\
\midrule
\multirow{2}{*}{Optics}
 & Radiative Sky & 3,724 & 94 & 39.4$\times$ & 32.05 & 44.68 & 76.36 & 99.21 & 74.71 & \textbf{120.52 / 120.21} & 100\% \\
 & Optics \& Kerr & 2,232 & 96 & 23.4$\times$ & 79.86 & 50.24 & 59.73 & 60.61 & 65.14 & \textbf{124.25 / 124.00} & 100\% \\
\midrule
\multirow{2}{*}{Mechanics}
 & Waves \& Ascent & 38,586 & 115 & 334.9$\times$ & 99.91 & 29.16 & 57.46 & 58.23 & 64.36 & \textbf{117.85 / 118.02} & 100\% \\
 & Aero \& Propulsion & 44,192 & 147 & 301.5$\times$ & 113.96 & 21.86 & 47.80 & 101.16 & 72.33 & \textbf{124.53 / 124.28} & 100\% \\
\midrule
\multirow{2}{*}{Microphys.}
 & Quantum \& StatMech & 8,136 & 130 & 62.8$\times$ & 88.57 & 19.41 & 48.03 & 59.84 & 68.23 & \textbf{131.88 / 131.66} & 100\% \\
 & Photonics, Ion \& QED & 114,959 & 208 & 553.0$\times$ & 88.61 & 21.30 & 54.61 & 73.37 & 68.23 & \textbf{137.78 / 137.54} & 100\% \\
\midrule
\multirow{2}{*}{Macrophys.}
 & Plasma, Climate \& Astro & 332,881 & 130 & 2,551$\times$ & 66.58 & 26.94 & 56.68 & 94.19 & 78.92 & \textbf{128.26 / 127.12} & 100\% \\
 & Circuits, Bio \& Audio & 135,335 & 125 & 1,080$\times$ & 77.58 & 29.05 & 51.81 & 90.14 & 80.61 & \textbf{126.88 / 127.13} & 100\% \\
\midrule
\multirow{2}{*}{Regimes}
 & Regime I (19) & 20,479 & 130 & 157.4$\times$ & 44.64 & 32.68 & 55.71 & 81.98 & 73.11 & \textbf{125.17 / 124.82} & 100\% \\
 & Regime II (13) & 50,920 & 122 & 416.3$\times$ & 133.88 & 26.90 & 57.81 & 76.10 & 69.31 & \textbf{128.42 / 128.34} & 100\% \\
\midrule
\textbf{Overall} & \textbf{All 32 Loops} & \textbf{29,650} & \textbf{127} & \textbf{233.7$\times$} & \textbf{80.89} & \textbf{30.33} & \textbf{56.56} & \textbf{79.59} & \textbf{71.57} & \textbf{126.49 / 126.25} & \textbf{100\%} \\
\bottomrule
\end{tabular}
\end{table*}

\begin{figure*}[b!]
\centering
\includegraphics[width=\textwidth]{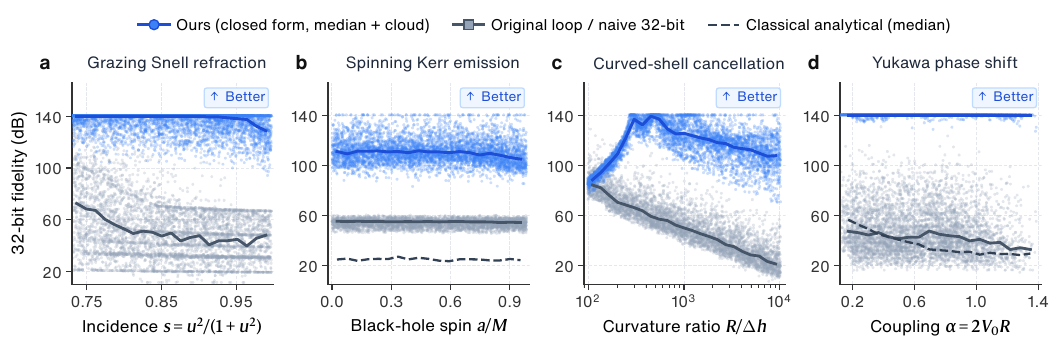}
\Description{Four high-density scatter plots of 32-bit continuum fidelity in decibels across grazing Snell refraction, spinning Kerr emission, spherical ozone cancellation, and Yukawa scattering shift.}
\caption{Pointwise 32-bit fidelity across grazing Snell, spinning Kerr, spherical ozone, and Yukawa scattering.}
\label{fig:scatters}
\end{figure*}

\subsection{Two-Regime Results and Strong Baselines}

We evaluate all 32 independent loops on unified continuum oracles across held-out and fresh-seed draws.
Baselines cover verbatim \textbf{World-Code Loops}, classical laws~\citep{bertrand1873theoreme,landau1937transitions,huang1950fcentres,head1958entrainment,abbott1959wing,kerr1963spinning,lindhard1963range,calogero1967scattering,watson1967asymmetric,morse1968acoustics,budyko1969climate,sellers1969climate,hinton1976toroidal,ziegler1985stopping,fenton1988wave,koren1996tubes,chevallier2001dark,linder2003expansion,mattingly2006propulsion,adkins2007precession,heyl2013dqpt,ning2014bem}, \textbf{Raw SR}, \textbf{PySR+$\Phi_0$} (60\,s on base invariants), \textbf{Chebyshev}, \textbf{Multilinear LUTs}, and univariate \textbf{AAA}~\citep{nakatsukasa2018aaa}.

Table~\ref{tab:main} shows two core findings (per-kernel scores in Appendix~\ref{app:tasks}).
First, certified surrogates cut geometric-mean ALU cost by \textbf{233.7$\times$} and outperform every baseline on all eight domain means and on thirty of thirty-two individual loops (high-degree Chebyshev edges out only two smooth radiative kernels at several times higher ALU cost); fresh draws match test scores closely, confirming zero selection leakage.
Second, under the fixed display threshold, \textbf{Regime~I} (nineteen discretization-limited loops) gains strictly in both speed and fidelity, while \textbf{Regime~II} (thirteen over-iterated solvers) compresses compute by over two orders of magnitude above display tolerance.

\paragraph{Approximation Theory and Lookup Baselines.}
We fit Chebyshev tensors and multilinear LUTs directly inside base invariants $\Phi_{0}$ (Appendix~\ref{app:proofs}; Table~\ref{tab:approx_baselines}).
High-degree Chebyshev still trails sharply in 32-bit fidelity at nearly double our geometric-mean ALU cost near stiff boundaries and singular knees.
Multilinear tables cap memory inside $\Phi_{0}$ (whereas raw multidimensional grids span megabytes to gigabytes) yet plateau below our fidelity with long build stalls unsuitable for single-entry worlds.
Univariate AAA fails on multivariate kernels and triggers Froissart poles on over half of tested slices, showing why coordinate collapse and exact envelopes beat generic bases.

\paragraph{Representative Closed-Form Discoveries.}
Four certified laws illustrate how invariant collapse and envelopes replace wild loops; for implicit roots, surrogates remain branchless fixed-depth closed forms pairing a learned starter with one or two unrolled updates to eliminate data-dependent runtime iteration:

\emph{Grazing Snell Quartic.}
In \texttt{caustic-volume}, collapsing $(R, H, D, \eta)$ onto similarity ratios
$\alpha = D / (\eta H + D)$, $\omega = 1 - \alpha$,
and $u^{2} = R^{2}(\eta^{2}-1)/(\eta H + D)^{2}$ replaces a three-step shader loop with a rational starter and two fixed-point updates:
\begin{equation}
  \begin{aligned}
    \sigma_{0} &= \omega + \frac{\alpha}{(\alpha u^{2} + 0.43)^{2} + 0.61}, \\
    \sigma_{k+1} &= \frac{\omega \rho_{k}^{3} + \alpha \sigma_{k}^{3}}{\rho_{k}^{3} - \alpha u^{2}}, \quad \hat{r} = \frac{R\omega(\rho_{1}^{3} - \alpha u^{2})}{\omega \rho_{1}^{3} + \alpha \sigma_{1}^{3}},
  \end{aligned}
  \label{eq:snell_law}
\end{equation}
with $\rho_{k} = \sqrt{u^{2} + \sigma_{k}^{2}}$, cutting ALU cost while staying accurate deep into grazing refraction (Figure~\ref{fig:scatters}a).

\emph{Cancellation-Free Spherical Ozone.}
\begin{figure*}[t]
\centering
\includegraphics[width=\textwidth]{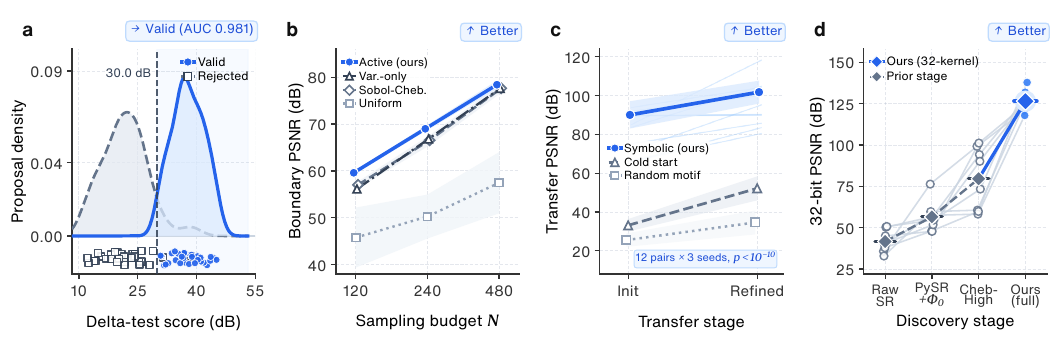}
\Description{Four ablation plots evaluating 32-kernel Delta-test screening, zero-oracle active committee sampling across budgets, 12-pair symbolic memory transfer, and discovery stage progression.}
\caption{Ablations on 32-kernel Delta-test screening, active sampling, 12-pair memory transfer, and stage progression.}
\label{fig:ablations}
\end{figure*}
Textbook \texttt{arsinh} forms cancel in single precision when subtracting huge nearly equal squares $R_{\oplus}^{2} - p^{2}$ (Figure~\ref{fig:scatters}c).
Factoring shell chords via $u_{\mathrm{ray}} = (R_{\oplus} + h_{\mathrm{obs}})\mu$ and shell altitude $h_{\ell}$ gives
\begin{equation}
  w_{\ell} = \sqrt{\max\bigl(0,\, u_{\mathrm{ray}}^{2} + (h_{\ell} - h_{\mathrm{obs}})(2R_{\oplus} + h_{\ell} + h_{\mathrm{obs}})\bigr)},
  \label{eq:ozone_chord}
\end{equation}
yielding a transcendental-free radical-polynomial form that removes horizon staircases in single precision.

\emph{Tokamak Finite-Orbit Banana Width.}
In a guiding-center plasma world~\citep{hinton1976toroidal}, thin-orbit formulas fail at realistic gyroradii $\rho_{\star}$.
Formulating the canonical toroidal-momentum residual in inverse aspect ratio $\varepsilon$, safety factor $q$, and pitch $\xi_{0}$,
\begin{equation}
  F(\Delta) = \frac{\Delta(2\varepsilon + \Delta)}{2q} - \rho_{\star}\!\left(\frac{(1+\varepsilon)\xi_{0}}{D_{0}} + \frac{(1+\varepsilon+\Delta)v_{\parallel}}{D}\right),
  \label{eq:tokamak_law}
\end{equation}
with normalized field strengths $D_{0}, D$ and parallel speed $v_{\parallel}$, a flux starter plus one Newton step cuts 3D RK4 cost by four orders of magnitude while improving single-precision accuracy.

\emph{Pole-Free Yukawa $s$-Wave Scattering.}
Inside a quantum simulator~\citep{yukawa1935interaction,calogero1967scattering}, collapsing inputs onto
$\alpha = 2V_{0}R$ and $\kappa = R\sqrt{2E}$
locks the first-Born envelope $\delta_{\mathrm{Born}} = \frac{\alpha}{4\kappa}\ln(1 + 4\kappa^{2})$:
\begin{equation}
  \hat{\delta}_{0}(\alpha, \kappa) = \arctan\!\left(\delta_{\mathrm{Born}}(\alpha, \kappa)\,\frac{1 + \alpha P(\alpha, u, v)}{1 + \alpha Q(\alpha, u, v)}\right),
  \label{eq:yukawa_law}
\end{equation}
with rationalized momentum variables $(u, v)$, replacing a 320-step Numerov loop (Figure~\ref{fig:scatters}d; Appendix~\ref{app:demos}).
Similar collapses resolve airfoil panels, boundary layers, dark-energy turnover, triodes, ion stopping, and albedo (Figure~\ref{fig:pareto}).

\setcounter{dbltopnumber}{1}
\subsection{Disentangling Discovery Mechanisms}

\begin{table}[b!]
\centering
\caption{Zero-oracle committee sampling (8 kernels).}
\label{tab:sampling}
\small
\setlength{\tabcolsep}{3.0pt}
\begin{tabular}{llrrr}
\toprule
\textbf{Metric} & \textbf{Strategy} & \textbf{120 Pts} & \textbf{240 Pts} & \textbf{480 Pts} \\
\midrule
\multirow{4}{*}{Bound. dB}
 & Uniform & 45.78$\pm$6.40 & 50.27$\pm$4.69 & 57.48$\pm$6.53 \\
 & Sobol-Cheb. & 57.03$\pm$0.71 & 66.55$\pm$1.09 & 77.61$\pm$0.94 \\
 & Variance-Only & 56.14$\pm$1.28 & 66.81$\pm$1.41 & 77.60$\pm$0.54 \\
 & Active (Ours) & \textbf{59.60$\pm$0.37} & \textbf{68.99$\pm$0.54} & \textbf{78.39$\pm$0.86} \\
\midrule
\multirow{4}{*}{Geo $\varepsilon_{\max}$}
 & Uniform & 0.03013 & 0.01733 & 0.00845 \\
 & Sobol-Cheb. & 0.00639 & 0.00258 & 0.00072 \\
 & Variance-Only & 0.00701 & 0.00218 & 0.00068 \\
 & Active (Ours) & \textbf{0.00439} & \textbf{0.00168} & \textbf{0.00064} \\
\bottomrule
\end{tabular}
\end{table}

\begin{table}[t]
\centering
\caption{Component removal and memory transfer.}
\label{tab:memory_engine}
\small
\setlength{\tabcolsep}{2.7pt}
\begin{tabular}{llrrrr}
\toprule
\textbf{Study} & \textbf{Variant} & \textbf{FP32 dB} & \textbf{Geo $\varepsilon_{\max}$} & \textbf{Safe} & \textbf{Effect} \\
\midrule
\multirow{4}{*}{Removal}
 & Full Method & 85.57$\pm$0.31 & \textbf{0.00039} & \textbf{100\%} & Base \\
 & $-$ Invar. Red. & 46.95$\pm$0.19 & 0.01958 & 100\% & 50.1$\times$ err \\
 & $-$ Active Samp. & 85.82$\pm$2.14 & 0.00083 & 100\% & 6.8$\times$ std \\
 & $-$ Interval Cert. & 87.39$\pm$0.33 & 0.00032 & 75.0\% & Pole fail \\
\midrule
\textbf{Study} & \textbf{Initialization} & \textbf{Init dB} & \textbf{Final dB} & \textbf{Pass} & \textbf{Rounds} \\
\midrule
\multirow{3}{*}{Memory}
 & Cold Start & 33.13 & 52.17 & 0.0\% & 4.00 \\
 & Random Templ. & 25.51 & 34.61 & 0.0\% & 4.00 \\
 & Symbolic Mem. & \textbf{90.04} & \textbf{101.77} & \textbf{55.6\%} & \textbf{1.97} \\
\bottomrule
\end{tabular}
\end{table}

Which components drive certified accuracy?
Figure~\ref{fig:ablations} and Tables~\ref{tab:sampling}--\ref{tab:memory_engine} isolate each mechanism across multi-seed runs.

\emph{Coordinate screening is the single largest lever.}
Across all thirty-two canonical loops, the Delta-test screen separates valid from lossy maps with zero misses, and leave-one-out cutoffs match a fixed threshold (Figure~\ref{fig:ablations}a).
Fixed-budget component removal across eight domains shows omitting one invariant collapses fidelity and inflates worst-case error fifty-fold (Table~\ref{tab:memory_engine}).

\emph{Zero-oracle active sampling stabilizes tail boundaries.}
Committee disagreement ranks first at every budget on boundary PSNR and worst-case error (Figure~\ref{fig:ablations}b; Table~\ref{tab:sampling}).
Removing active sampling doubles boundary error and inflates cross-seed variance nearly seven-fold (Table~\ref{tab:memory_engine}).

\emph{Interval bounds and symbolic memory serve distinct roles.}
Dropping interval certification admits real near-pole failures across one-quarter of multi-seed runs.
Across twelve strictly cross-repository pairs over three seeds without copied constants, structural memory lifts initial and final fidelity while halving rounds (Wilcoxon $p < 10^{-10}$; Figure~\ref{fig:ablations}c).

\begin{figure*}[t]
\centering
\includegraphics[width=\textwidth]{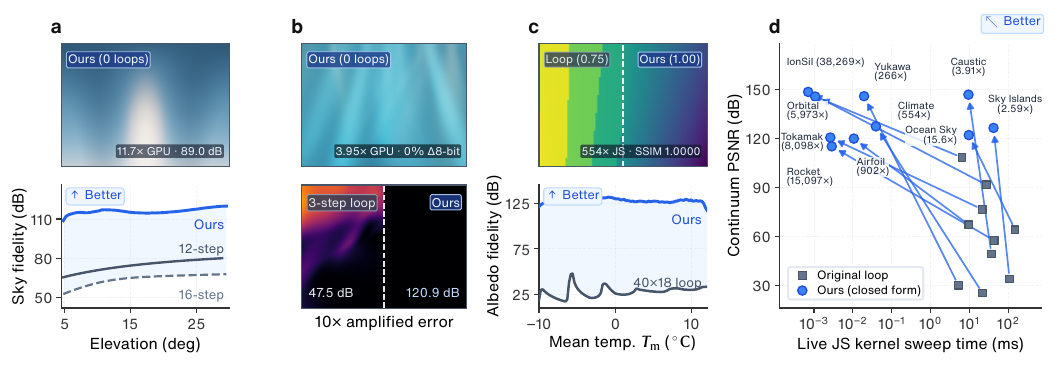}
\Description{Live WebGL2 sky and caustic renders with error maps, climate albedo fidelity profile, and ten-world JavaScript kernel speedup versus continuum PSNR shift.}
\caption{Live WebGL2 sky and caustic parity, climate albedo fidelity, and ten-world JS kernel speedups.}
\label{fig:dropin}
\end{figure*}

\subsection{Live WebGL2 and JS Verification}

Do ALU cuts yield measurable latency and visual gains inside unmodified browser worlds?
We patch ten standalone worlds spanning WebGL2 shaders and JavaScript engines, profiling hardware-timed passes on a discrete desktop-class GPU via disjoint timer queries alongside interleaved JavaScript batches (Table~\ref{tab:dropin}; Figure~\ref{fig:dropin}); every world runs with zero NaN, Inf, or WebGL errors.

\begin{table}[b!]
\centering
\caption{Live kernel and full-frame speedups (10 worlds).}
\label{tab:dropin}
\small
\setlength{\tabcolsep}{2.1pt}
\begin{tabular}{llrrrrr}
\toprule
\textbf{Tier} & \textbf{World} & \textbf{Kern.} & \textbf{Full} & \textbf{Frac.} & \textbf{Scene dB} & \textbf{Visual} \\
\midrule
\multirow{3}{*}{GPU}
 & Ocean Sky (MIT) & 11.7$\times$ & 5.67$\times$ & 90.6\% & 64 / 122 & 89.0 dB \\
 & Caustic Vol. & 3.95$\times$ & 1.75$\times$ & 57.5\% & 49 / 147 & 0\% diff \\
 & Sky Islands & 1.24$\times$ & 1.17$\times$ & 79.2\% & 34 / 126 & 88.5 dB \\
\midrule
\multirow{7}{*}{CPU}
 & Ion Stopping (MIT) & 38,269$\times$ & 2,366$\times$ & 100\% & 91 / 148 & 300 dB \\
 & Rocket Launch & 15,097$\times$ & 10,241$\times$ & 100\% & 57 / 115 & Exact \\
 & Plasma Expl. & 8,098$\times$ & 372.2$\times$ & 99.7\% & 76 / 120 & Exact \\
 & Orbital Prec. (MIT) & 5,973$\times$ & 50.5$\times$ & 98.0\% & 108 / 146 & 300 dB \\
 & Airfoil (MIT) & 902.5$\times$ & 109.8$\times$ & 99.2\% & 67 / 120 & 300 dB \\
 & Climate Sim & 554.1$\times$ & 252.6$\times$ & 99.8\% & 25 / 127 & 0.999999 \\
 & Quantum (BSD) & 266.5$\times$ & 177.3$\times$ & 99.8\% & 30 / 146 & Exact \\
\bottomrule
\end{tabular}
\end{table}

Table~\ref{tab:dropin} confirms Amdahl's law alongside per-scene fidelity (full-domain scores in Table~\ref{tab:all_tasks}).
On GPU passes, Ocean Sky achieves \textbf{11.7$\times$} kernel speedup while removing banding, caustics eliminate differing pixels, and Sky Islands reflects warp-branching limits.
On CPU engines, replacing ion-stopping, orbital, panel, and ODE loops yields orders-of-magnitude full speedup with bit-exact parity.

\subsection{True Out-of-Box Physical Extrapolation}
\label{sec:ood}

We evaluate surrogates strictly outside training invariant boxes across twenty-eight loops (Table~\ref{tab:ood}; Figure~\ref{fig:app_baselines}b).

\begin{table}[t!]
\centering
\caption{True out-of-box extrapolation (FP32 dB).}
\label{tab:ood}
\small
\setlength{\tabcolsep}{2.7pt}
\begin{tabular}{llrrrr}
\toprule
\textbf{Domain} & \textbf{OOD Regime} & \textbf{Class.} & \textbf{LUT} & \textbf{Cheb-H} & \textbf{Ours} \\
\midrule
\multirow{3}{*}{Optics / GR}
 & Grazing Refraction & 23.91 & 28.40 & $-$47.07 & \textbf{160.33} \\
 & Sapphire Ball-Lens & 42.99 & 53.80 & 68.97 & \textbf{121.37} \\
 & Extremal Kerr Spin & 41.55 & 33.48 & 33.23 & \textbf{91.23} \\
\midrule
\multirow{3}{*}{Plasma / Astro}
 & Spher. Tokamak $dr$ & 18.51 & 25.53 & 26.92 & \textbf{109.25} \\
 & Orbital Precession & 24.86 & 36.24 & 65.22 & \textbf{113.02} \\
 & High-Bo Capillary & 4.60 & 25.29 & $-$116.44 & \textbf{80.31} \\
\midrule
\multirow{4}{*}{Quant. / Eng.}
 & Strong Yukawa $p$ & 15.95 & 14.07 & $-$27.38 & \textbf{91.64} \\
 & Franck--Condon Rate & 24.53 & 27.05 & 20.56 & \textbf{120.48} \\
 & Diode-Clipper Harm. & 30.43 & 33.12 & $-$40.04 & \textbf{92.83} \\
 & Ion Stopping Range & 34.44 & 76.74 & 93.25 & \textbf{124.58} \\
\midrule
\textbf{Overall} & \textbf{28-Kernel Mean} & \textbf{23.97} & \textbf{28.63} & \textbf{39.42} & \textbf{100.80} \\
\bottomrule
\end{tabular}
\end{table}

Across all twenty-eight loops, certified surrogates remain finite everywhere with high fidelity (Table~\ref{tab:ood}).
Clamped tables freeze, while high-degree Chebyshev tensors suffer Runge blowup on grazing refraction, capillary waves, diode clippers, and quantum scattering; where maps stay smooth, Chebyshev tracks closely, showing physics-locked envelopes win decisively near singular transitions.

\section{Limitations and Conclusion}

\paragraph{Limitations.}
Closed-form distillation targets smooth integrals, roots, linear solves, and trajectories reducible to low-dimensional invariants; branched marches, stateful textures, chaos, and noise lie outside scope.
GPU gains follow Amdahl's law and warp branching, and certificates assume standard \texttt{highp float} rounding rather than fast-math reordering or mobile \texttt{mediump}.

\paragraph{Conclusion.}
Code worlds reveal that wild simulation loops are noisy projections of coupled continuum physics.
Grounding distillation in converged oracles, coordinate screening, committee sampling, and interval certification uncovers verified closed forms outperforming runtime loops, classical laws, Chebyshev tensors, and tables inside and outside training bounds.

Two lessons follow for researchers and agent builders.
First, single-entry worlds should replace non-elementary hot loops with certified invariant surrogates rather than trading accuracy for coarse stepping.
Second, discovery suites should enforce prior-art screening, continuum fidelity, out-of-box extrapolation, and numerical safety.

\clearpage
\bibliographystyle{ACM-Reference-Format}
\bibliography{references}

\clearpage
\onecolumn
\appendix
\renewcommand{\thetable}{A\arabic{table}}
\renewcommand{\thefigure}{A\arabic{figure}}
\setcounter{table}{0}
\setcounter{figure}{0}

\begin{multicols}{2}
\section{Complete Benchmark Analysis and Setup}
\label{app:tasks}

Each of the eight benchmark domains contains four independent solver loops screened against prior closed-form literature (frozen before December 2026) and drawn from thirty distinct standalone HTML repositories (zero shared-loop dual-output pairs), with twenty-four of thirty-two loops under explicit MIT, BSD-3-Clause, or Apache-2.0 licenses (Table~\ref{tab:all_tasks}).
Every candidate is selected strictly on a disjoint validation split before untouched held-out test and fresh-seed evaluation, and all thirty-two certified formulas pass outward-rounded single-precision interval checks with zero poles, bad roots, invalid logs, or overflow.

Table~\ref{tab:all_tasks} confirms the two-regime boundary across every domain: nineteen discretization-limited loops (Regime~I) achieve strict Pareto wins in both arithmetic cost and 32-bit continuum accuracy, while thirteen over-iterated solvers (Regime~II) compress compute by over two orders of magnitude above display tolerance.
Implementation uses Gemini 4 Neon inside the Antigravity agent harness alongside \textsc{PySR}~\citep{cranmer2023pysr} and \textsc{PSRN}~\citep{ruan2026pse} with standard multi-population settings (60\,s per round, double-precision fitting, trust-region polishing, and hardware WebGL2 disjoint timer queries on a discrete GPU); \ifdefined\isarxiv all thirty-two domain boxes, formulas, license lists, and interval certificates are released at \href{https://github.com/x66ccff/code-world-formulas}{\textcolor[HTML]{0052CC}{\texttt{https://github.com/x66ccff/code-world-formulas}}}.\else all thirty-two domain boxes, formulas, license lists, and interval certificates are provided in the supplement.\fi
\end{multicols}

\begin{table}[h!]
\centering
\caption{Per-loop ALU cost and 32-bit continuum PSNR (dB) across all 32 independent world-code loops.}
\label{tab:all_tasks}
\small
\renewcommand{\arraystretch}{0.91}
\setlength{\tabcolsep}{3.3pt}
\begin{tabular}{llrrrrrrrrr}
\toprule
 & & \multicolumn{3}{c}{\textbf{Hardware ALU Cost}} & \multicolumn{6}{c}{\textbf{FP32 PSNR (dB)}} \\
\cmidrule{3-5}\cmidrule{6-11}
\textbf{Domain} & \textbf{Physical Kernel} & \textbf{Loop} & \textbf{Ours} & \textbf{Cut} & \textbf{Loop32} & \textbf{Class.} & \textbf{PySR+$\Phi_0$} & \textbf{Cheb-H} & \textbf{Ours32} & \textbf{Fresh32} \\
\midrule
\multirow{4}{*}{Radiative Sky}
 & Spherical Ozone & 260 & 76 & 3.4$\times$ & 35.18 & 57.70 & 126.64 & 143.11 & \textbf{126.85} & 126.34 \\
 & Auroral Radiance & 960 & 30 & 32.0$\times$ & 35.03 & 72.05 & 84.79 & 144.35 & \textbf{131.22} & 131.02 \\
 & Multi-Scat. Sky & 159,488 & 249 & 640.5$\times$ & 20.96 & 6.04 & 36.26 & 54.20 & \textbf{105.58} & 105.26 \\
 & Limb Double Int. & 4,832 & 140 & 34.5$\times$ & 37.03 & 42.94 & 57.74 & 55.19 & \textbf{118.42} & 118.21 \\
\midrule
\multirow{4}{*}{Optics \& Kerr}
 & Grazing Snell Root & 87 & 58 & 1.5$\times$ & 47.97 & 63.67 & 70.43 & 49.22 & \textbf{124.57} & 121.69 \\
 & Slab Snell Angle & 126 & 59 & 2.1$\times$ & 45.96 & 53.64 & 63.43 & 64.89 & \textbf{136.53} & 137.04 \\
 & Ball-Lens Deviation & 73,500 & 109 & 674.3$\times$ & 145.65 & 40.64 & 53.39 & 81.65 & \textbf{131.61} & 130.25 \\
 & Kerr Disk Emission & 30,800 & 224 & 137.5$\times$ & 79.88 & 43.02 & 51.68 & 46.68 & \textbf{104.31} & 107.02 \\
\midrule
\multirow{4}{*}{Waves \& Ascent}
 & Capillary-Gravity & 864 & 58 & 14.9$\times$ & 155.63 & 40.12 & 51.22 & 33.13 & \textbf{114.87} & 115.22 \\
 & Fenton Water Wave & 104,400 & 120 & 870.0$\times$ & 157.55 & 52.23 & 76.13 & 23.51 & \textbf{110.66} & 111.15 \\
 & Linear-Drag Pitch & 40,180 & 120 & 334.8$\times$ & 29.08 & 27.98 & 57.51 & 90.35 & \textbf{130.86} & 131.43 \\
 & Gravity-Turn Loss & 611,633 & 211 & 2,899$\times$ & 57.39 & $-$3.70 & 44.98 & 85.93 & \textbf{115.01} & 114.29 \\
\midrule
\multirow{4}{*}{Quantum \& StatMech}
 & Yukawa $s$-Wave & 23,074 & 119 & 193.9$\times$ & 30.01 & 28.01 & 55.03 & 73.48 & \textbf{145.73} & 145.83 \\
 & Yukawa $p$-Wave & 24,694 & 140 & 176.4$\times$ & 21.06 & 25.08 & 42.89 & 59.00 & \textbf{133.94} & 133.47 \\
 & Ising Quench Rate & 17,600 & 223 & 78.9$\times$ & 149.71 & 14.53 & 46.96 & 61.41 & \textbf{127.49} & 127.74 \\
 & Landau Quintic & 437 & 76 & 5.8$\times$ & 153.49 & 10.01 & 47.23 & 45.45 & \textbf{120.36} & 119.58 \\
\midrule
\multirow{4}{*}{Aero \& Propulsion}
 & Airfoil Panel Lift & 139,040 & 111 & 1,253$\times$ & 67.02 & 47.26 & 61.25 & 103.18 & \textbf{119.75} & 119.43 \\
 & Turbulent Momentum & 13,485 & 217 & 62.1$\times$ & 119.49 & 20.59 & 40.81 & 90.99 & \textbf{114.94} & 112.91 \\
 & Propeller Tip-Loss & 23,434 & 152 & 154.2$\times$ & 142.30 & 9.78 & 38.37 & 79.28 & \textbf{130.56} & 131.43 \\
 & Two-Spool Turbofan & 86,800 & 126 & 688.9$\times$ & 127.02 & 9.82 & 50.79 & 131.17 & \textbf{132.85} & 133.37 \\
\midrule
\multirow{4}{*}{Plasma, Climate \& Astro}
 & Tokamak Banana $dr$ & 1,764,000 & 163 & 10,822$\times$ & 76.42 & 30.34 & 45.58 & 69.23 & \textbf{120.42} & 117.96 \\
 & Climate Bond Albedo & 20,051 & 60 & 334.2$\times$ & 25.20 & 18.64 & 63.57 & 114.36 & \textbf{127.25} & 127.28 \\
 & Orbital Precession & 246,000 & 104 & 2,365$\times$ & 108.16 & 34.81 & 78.55 & 92.01 & \textbf{145.50} & 144.80 \\
 & Dark-Energy Peak & 1,411,200 & 285 & 4,952$\times$ & 56.54 & 23.95 & 39.02 & 101.16 & \textbf{119.86} & 118.46 \\
\midrule
\multirow{4}{*}{Circuits, Bio \& Audio}
 & Koren Triode Bias & 161,631 & 131 & 1,234$\times$ & 142.17 & 43.31 & 56.53 & 94.35 & \textbf{134.28} & 134.90 \\
 & Diode-Clipper Harm. & 162,816 & 120 & 1,357$\times$ & 30.66 & 12.73 & 33.07 & 59.65 & \textbf{119.89} & 119.75 \\
 & Skate-Skiing Balance & 1,821,033 & 145 & 12,559$\times$ & 95.23 & 39.20 & 67.76 & 86.46 & \textbf{114.56} & 114.55 \\
 & Mach Flyover SEL & 7,000 & 108 & 64.8$\times$ & 42.28 & 20.96 & 49.90 & 120.10 & \textbf{138.77} & 139.33 \\
\midrule
\multirow{4}{*}{Photonics, Ion \& QED}
 & Sky Radiance Blue & 3,856 & 313 & 12.3$\times$ & 63.92 & 26.52 & 36.64 & 68.66 & \textbf{121.92} & 121.63 \\
 & Franck--Condon Rate & 296,461 & 459 & 645.9$\times$ & 46.52 & 24.04 & 37.99 & 54.97 & \textbf{137.36} & 136.07 \\
 & Asym.-Top Eigenval. & 105,922 & 114 & 929.1$\times$ & 152.51 & 4.80 & 64.75 & 51.27 & \textbf{143.49} & 142.75 \\
 & Ion Stopping Range & 1,442,400 & 114 & 12,653$\times$ & 91.48 & 29.85 & 79.04 & 118.58 & \textbf{148.34} & 149.73 \\
\bottomrule
\end{tabular}
\end{table}

\clearpage

\begin{multicols}{2}
\section{Code-to-Formula Distillation Examples}
\label{app:demos}

\begin{figure}[h!]
\centering
\includegraphics[width=\textwidth]{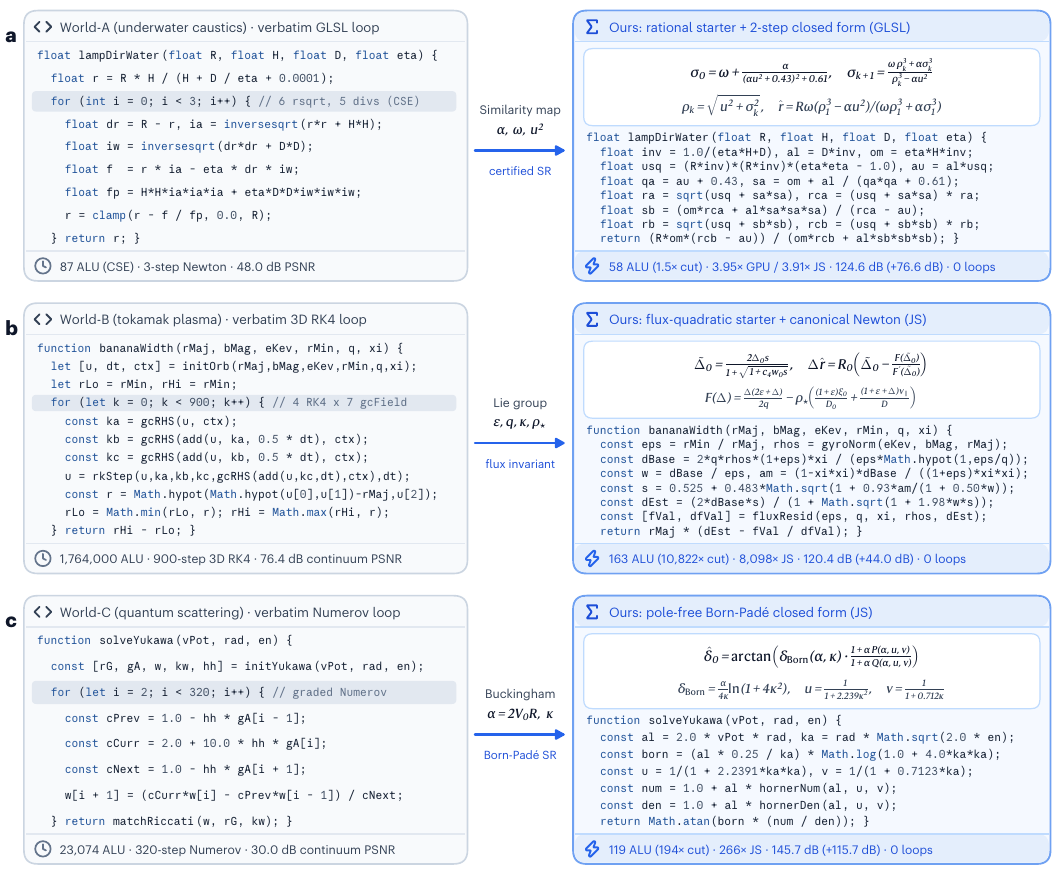}
\Description{Three side-by-side code and formula transformations from verbatim HTML runtime loops on the left to discovered closed-form surrogates and drop-in zero-loop code on the right for underwater caustics, tokamak banana width, and Yukawa scattering.}
\caption{Code-to-formula distillation for underwater caustics, tokamak banana width, and Yukawa scattering.}
\label{fig:code_demo}
\end{figure}

To show how non-closed-form simulation loops inside standalone HTML worlds become compact drop-in expressions, Figure~\ref{fig:code_demo} traces three verbatim transformations spanning GPU fragment optics, million-cycle fusion plasma integration, and quantum scattering (anonymized as World-A, World-B, and World-C; licensed repository provenance is archived in our license list).
Each left panel displays the exact runtime loop mined from the original GLSL shader or JavaScript engine.
Each right panel pairs the discovered closed-form surrogate with its zero-loop drop-in routine and measured arithmetic, live runtime, and continuum fidelity gains.

Across all three archetypes, invariant collapse and exact envelopes yield branchless fixed-depth closed-form surrogates preserving exact drop-in signatures without data-dependent runtime iteration.
In World-A (Figure~\ref{fig:code_demo}a), the CSE-hoisted \texttt{inversesqrt} shader loop (87 ALU) collapses via $(\alpha, \omega, u^{2})$ into a certified rational starter and two fixed-point updates accurate deep into grazing refraction.
In World-B (Figure~\ref{fig:code_demo}b), canonical toroidal-flux conservation replaces a 900-step 3D Runge--Kutta guiding-center loop with a rationalized quadratic-flux starter and single Newton step, cutting arithmetic cost by four orders of magnitude.
In World-C (Figure~\ref{fig:code_demo}c), locking the exact first-Born envelope replaces a 320-step graded Numerov solver with a pole-free Born--Pad\'e expression accurate near single-precision saturation.
\end{multicols}

\clearpage

\begin{multicols}{2}
\section{Proofs and Approximation Baselines}
\label{app:proofs}

\paragraph{Proof of Proposition~\ref{prop:regimes}.}
By the triangle inequality in $L^{2}(\mathcal{P}_{\mathcal{D}})$, loop continuum error splits into discretization and single-precision rounding:
$e_{\mathrm{loop}} \le \|k_{\mathrm{loop}} - k^{\star}\|_{2} + \|\tilde{k}_{\mathrm{loop,fp32}} - k_{\mathrm{loop}}\|_{2} \le c_{1}N_{\mathrm{step}}^{-q} + \kappa_{\mathrm{loop}}\varepsilon_{\mathrm{fp32}}$, and similarly $e_{f} \le \|f - k^{\star}\|_{2} + \kappa_{f}\varepsilon_{\mathrm{fp32}}$.
Evaluating $e_{\mathrm{loop}}$ against the a priori display tolerance $\tau_{\mathrm{disp}} = 80\,\mathrm{dB}$ partitions kernels into the two regimes before fitting.

\paragraph{Proof of Proposition~\ref{prop:dg}.}
Write $y_{i} = h(z_{i}) + \eta_{i}$ with $z_{i} = \Phi(x_{i})$ and $\mathbb{E}[\eta_{i} \mid z_{i}] = 0$.
Expanding $(y_{i} - y_{\nu(i)})^{2}$ conditionally on $\{z_{i}\}$ cancels cross terms, yielding
$\mathbb{E}[\hat{\sigma}_{\mathrm{nn}}^{2}(\Phi)] = v_{\mathrm{loss}} + \frac{1}{2N}\sum_{i=1}^{N}\mathbb{E}[(h(z_{i}) - h(z_{\nu(i)}))^{2}] \ge v_{\mathrm{loss}}$.
Under bounded density on compact $\mathcal{Z} \subset \mathbb{R}^{p}$, nearest-neighbor spacing obeys $\mathbb{E}[\|z_{i} - z_{\nu(i)}\|^{2}] \le 2 C_{p} N^{-2/p}$; $L$-Lipschitz continuity of $h$ gives the upper bound $v_{\mathrm{loss}} + C_{p} L^{2} N^{-2/p}$.

\paragraph{Proof of Proposition~\ref{prop:soundness}.}
Outward-rounded 24-bit interval arithmetic satisfies inclusion: every single-precision input $z \in \mathcal{I}_{b}$ maps inside its operation enclosure under $\pm 4$-ULP transcendental widening.
Since $\{\mathcal{I}_{b}\}$ covers $\mathcal{D}_{\mathrm{box}}$, Eq.~\eqref{eq:interval_cert} prevents small divisors, negative radicands, non-positive logarithms, and overflow.
When $k^{\star}(x) = \psi_{\mathrm{asym}}(x)\,g^{\star}(\Phi(x))$ with $g^{\star}(\Phi(x)) \to 1$ and $g(\Phi(x)) \to 1$ analytically at the asymptotic limit, $f(x) / k^{\star}(x) = g(\Phi(x)) / g^{\star}(\Phi(x)) \to 1$, preserving exact leading asymptotic scaling; finite-offset out-of-box fidelity is verified empirically in Table~\ref{tab:ood}.

\begin{figure}[h!]
\centering
\includegraphics[width=\textwidth]{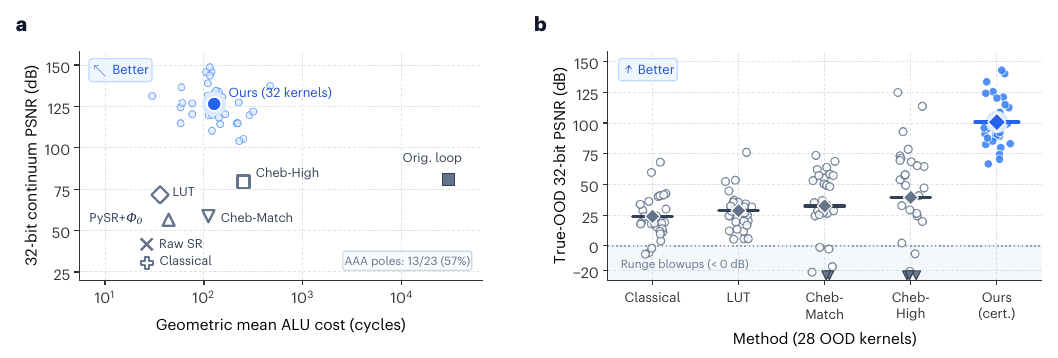}
\Description{Two-panel plot comparing strict-box ALU versus 32-bit PSNR across all 32 independent loops on the left, and true out-of-box 32-bit PSNR across 28 OOD loops on the right showing polynomial Runge blowups below zero decibels.}
\caption{Strict-box approximation baselines across 32 loops and true out-of-box fidelity across 28 OOD loops.}
\label{fig:app_baselines}
\end{figure}

\paragraph{Strict-Box and Out-of-Box Baselines.}
Table~\ref{tab:approx_baselines} and Figure~\ref{fig:app_baselines} compare certified closed forms against all approximation-theory, lookup-table, and symbolic baselines across all 32 independent loops and 28 out-of-distribution kernels, with Chebyshev tensors and multilinear LUTs generously fitted directly inside $\Phi_{0}$.
Certified surrogates surpass high-degree Chebyshev tensors at half the geometric-mean ALU cost, avoid multi-second table build stalls, eliminate spurious Froissart poles seen in univariate AAA slices, and preserve strong accuracy strictly outside training invariant boxes where polynomials diverge and tables clamp.
\end{multicols}

\begin{table}[h!]
\centering
\caption{Strict-box (32 loops) and out-of-box (28 loops) approximation, lookup, and symbolic baselines.}
\label{tab:approx_baselines}
\small
\renewcommand{\arraystretch}{0.88}
\setlength{\tabcolsep}{4.6pt}
\begin{tabular}{llrrrrr}
\toprule
\textbf{Category} & \textbf{Method} & \textbf{Geo. ALU} & \textbf{ID FP32} & \textbf{OOD FP32} & \textbf{Safety} & \textbf{Mem / Build} \\
\midrule
\multirow{2}{*}{Symbolic}
 & Raw SR & 26.4 & 41.68 & \textendash & Uncert. & 0 KB / 0 ms \\
 & PySR+$\Phi_{0}$ (60\,s) & 44.0 & 56.56 & \textendash & Uncert. & 0 KB / 0 ms \\
\midrule
\multirow{2}{*}{Chebyshev}
 & Matched-ALU & 111.1 & 58.69 & 32.51 & 100\% & 0 KB / 0 ms \\
 & High-Degree & 251.1 & 79.59 & 39.42 & 100\% & 0 KB / 0 ms \\
\midrule
\multirow{2}{*}{Table / Rat.}
 & Multilin. LUT & 36.0 & 71.57 & 28.63 & Clamped & 256 KB / 63.8 s \\
 & AAA (1D Slice) & 56.0 & \textendash & Diverges & 57\% poles & 0 KB / 0 ms \\
\midrule
\multirow{3}{*}{Reference}
 & Classical Law & 26.7 & 30.33 & 23.97 & Analytic & 0 KB / 0 ms \\
 & World Loop32 & 29,650 & 80.89 & \textendash & Baseline & 0 KB / 0 ms \\
 & \textbf{Ours (Certified)} & \textbf{126.9} & \textbf{126.49} & \textbf{100.80} & \textbf{100\%} & \textbf{0 KB / 0 ms} \\
\bottomrule
\end{tabular}
\end{table}

\end{document}